# Open Perception Error Models for Connected and Autonomous Driving

Luca Lusvarghi, *Member, IEEE*, Miguel Sepulcre, *Senior Member, IEEE*, Javier Gozalvez, *Fellow, IEEE,* Sergio Alacid Riquelme and Jaime Torres Gisbert

***Abstract*—Connected and Autonomous Vehicles (CAVs) rely on sensing and perception systems to detect and characterize objects in their surroundings. Modelling the performance of these systems by explicitly reproducing the underlying sensing and perception processes can be computationally demanding. Perception Error Models (PEMs) offer a computationally efficient alternative by statistically characterizing key perception metrics. This paper presents the first openly available set of statistical PEMs for CAVs equipped with three different real-world rooftop LiDAR models. Derived from CARLA-SUMO co-simulations using the Autoware autonomous driving stack, the proposed PEMs characterize object detection probability and confidence, longitudinal and lateral position estimation errors, and heading estimation errors at both the detection and validation stages. The proposed PEMs provide a computationally efficient abstraction of sensing and perception performance that can support a broad range of CAV research and engineering activities including, for example, virtual testing and large-scale simulations. Python and MATLAB implementations of all proposed PEMs are publicly released to facilitate reproducibility and further research.**

## I. INTRODUCTION

THE development and validation of an autonomous vehicle is a costly and challenging process that requires extensive testing to characterize the vehicle’s Operational Design Domain (ODD) and thoroughly assess its safety and robustness. It is typically performed combining real-world trials with the scale of virtual testing and simulations to enable a comprehensive evaluation under a wide range of operating conditions. In Connected and Autonomous Driving (CAD), vehicles share information, such as their detected objects and driving intentions, through Vehicle-to-Everything (V2X) communications. On the one hand, V2X connectivity enables new collaborative functionalities, such as cooperative perception and maneuver coordination, designed to enhance driving safety and efficiency. On the other hand, it introduces additional testing and evaluation challenges, as a Connected and Autonomous Vehicle’s (CAV) driving safety and performance does not exclusively depend on individual vehicle-level functionalities, but also on the information exchanged with others. Real-world trials involving multiple CAVs are particularly costly and logistically challenging. Virtual testing as well as large-scale CAD simulations also face significant computational challenges, mainly related with the implementation and simulation of each CAV’s sensing and perception functionalities. A CAV relies on multiple sensors, including cameras, LiDARs, and radars, which generate large volumes of raw data that must be processed with AI-based perception algorithms to detect and characterize surrounding objects (e.g., other road users and static obstacles). For example, a single CAV equipped with a rooftop LiDAR and five high-definition cameras can generate approximately 1 GB/s of raw data [1]. Scaling these sensing and perception simulation costs across tens or hundreds of CAVs can lead to prohibitive computational requirements that exceed the capabilities of commercially available hardware setups.

A common approach to address these computational challenges is to use Perception Error Models (PEMs). A PEM provides an accurate and computationally efficient abstraction of a CAV’s sensing and perception pipeline performance by statistically characterizing key perception metrics such as the object detection probability and the detected object’s position and heading estimation errors. Early PEMs relied on simplified assumptions rather than empirical data [2], [3]. They assumed that all objects within the ego-vehicle’s sensors line-of-sight range were detected and that position estimation errors followed a zero-mean Gaussian distribution, with standard deviation increasing linearly with object distance. More accurate and realistic PEMs implemented with deep neural networks trained on real-world datasets were proposed in [4] and [5]. The PEM in [4] uses a feed-forward neural network to model only the object detection probability, whereas the Transformer-based PEM in [5] additionally models position, heading, and speed estimation errors. Although the PEM in [5] provides a comprehensive modelling of a CAV’s sensing and perception performance, the computational requirements of its Transformer-based architecture may limit its scalability in large-scale evaluations. In addition, it is not openly available. More computationally efficient PEMs based on lightweight statistical models were proposed in [6] and [7]. The PEM in [6] focuses on position estimation errors only, whereas the PEM in

This work was funded by MICIU/AEI/10.13039/501100011033 and ERFD/EU (PID2023-150308OB-I00), and Generalitat Valenciana (CIAICO/2024/167). The authors are with the Networked Systems Laboratory, Universidad Miguel Hernández (UMH), Elche, Spain. Emails: {llusvarghi, msepulcre, j.gozalvez, sergio.alacid, jaime.torres}@umh.es. *(Corresponding author: Miguel Sepulcre)*.

[7] models the object detection probability as well as position and heading estimation errors using Markov chains and Gaussian random variables calibrated on real-world datasets. However, the PEM in [7] is also not openly available.

This paper advances the state-of-the-art by introducing the first openly available set of PEMs designed to provide a computationally efficient yet accurate modelling of key perception metrics relevant to a broad range of CAD research and evaluation activities. The proposed PEMs consist of lightweight statistical models calibrated using realistic synthetic datasets generated through a CAD simulation platform that combines CARLA-SUMO co-simulations with Autoware’s autonomous driving stack [8]. Specifically, the PEMs model the object detection probability and confidence as well as errors in the estimated position and heading of detected objects of an Autoware-based vehicle equipped with three different models of commercially available rooftop LiDAR. The proposed PEMs are designed as flexible, general-purpose models that can be readily integrated into a wide range of research and engineering activities requiring computationally efficient representations of a CAV sensing and perception performance. Potential applications include hardware-in-the-loop and vehicle-in-the-loop testing frameworks, large-scale CAD simulations, and any other testing and evaluation activities in which the CAV’s sensing and perception are components of a larger CAD system or functionality under study. Python and MATLAB implementations of all PEMs are publicly released at [9].

## II. METHODOLOGY

We derived the proposed PEMs by calibrating lightweight statistical models on a dataset of perception metrics obtained by comparing the ground-truth objects states provided by CARLA-SUMO co-simulations with the output of Autoware’s perception module across a large number of driving scenes.

### *A. Connected and Automated Driving Simulation Platform*

We generated the synthetic dataset used to calibrate the proposed PEMs using a CAD simulation platform that integrates CARLA-SUMO co-simulations and Autoware [8]. CARLA is a 3D simulator for autonomous driving research built on Unreal Engine 4 (UE4). In CARLA-SUMO co-simulations, it provides the high-fidelity rendering of the driving environment and a wide range of virtual sensors that can be used to realistically emulate the ego-vehicle’s onboard sensors. Supported sensors include cameras, radars, LiDARs, and Inertial Measurement Units (IMUs), and can be flexibly configured and positioned on the ego-vehicle to replicate different sensing setups. Previous studies have shown that CARLA sensors can accurately emulate their real-world counterparts if properly configured [10]. SUMO is a microscopic traffic simulator. In CARLA-SUMO co-simulations, it is used to control the mobility of all traffic participants surrounding the ego-vehicle, enabling the generation of realistic and reproducible mobility traces with fine-grained control over the road users’ behavior.

CARLA-SUMO co-simulations and Autoware are integrated through an open-source, low-latency ROS bridge [11]. The bridge retrieves the ego-vehicle’s raw onboard sensors data, such as LiDAR point clouds, from the CARLA-SUMO co-simulation and forwards it to the sensing module of the Autoware instance running on the ego-vehicle. The sensing module acts as the hardware abstraction layer, converting raw sensors measurements into synchronized data streams ready to be consumed by the perception module. In Autoware, the perception module transforms the onboard sensors data into an object-level representation of the surrounding environment through the object detection and validation stages. The detection stage instantiates one object detection algorithm for each sensor’s raw data stream. LiDAR-based object detection uses the CenterPoint algorithm [12]. Detected objects are subsequently processed by the validation stage, which filters false positive detections (also known as ghost objects) by checking each detected object’s position against the road layout and evaluating the number of points contained within each detection’s point cloud. Objects outside road boundaries or containing fewer points than a predefined threshold are discarded. Detected and validated objects are then forwarded to downstream modules, where they are used to generate the ego-vehicle’s planned trajectory and the corresponding control commands, such as the target velocity and steering angle. The ROS bridge closes the simulation loop by forwarding the control commands back to the CARLA-SUMO co-simulation, where the ego-vehicle’s position is updated and new onboard sensors data are generated.

### *B. Data Collection*

We collected the synthetic data required for the PEMs calibration on a four-lane-per-direction highway extracted from CARLA’s Town04 map, populated by the Autoware-based ego-vehicle and a target object, as illustrated in Fig. 1. This setting allows a controlled characterization of the ego-vehicle’s sensing and perception pipeline performance while removing any confounding effects. Both the ego-vehicle and target object were simulated using CARLA’s Tesla Model 3 vehicle type. The ego-vehicle was equipped with a single rooftop LiDAR configured to emulate the behavior of the Ouster OS2-128, OS2-64, or OS1-64 automotive LiDARs [13]. The main CARLA parameters for each LiDAR model were directly extracted from the manufacturer’s datasheets and are summarized in Table I. LiDAR parameters not shown in the table are set to their default values in CARLA. Data were collected over multiple simulation runs to obtain a statistically reliable number of samples for each LiDAR model. In each simulation, the ego-vehicle remained stationary on a randomly selected lane, while the target object was initially positioned 250 m behind the ego-vehicle and configured to travel at a constant speed of 50 km/h – controlled by SUMO – towards a goal destination located 250 m ahead of the ego-vehicle. The target object’s initial and destination lanes were also randomly selected. In each simulation, the following data were recorded at 10 Hz:

- The ground truth position, heading, and class of the target

object, retrieved from the CARLA-SUMO co-simulation.

- The position, heading, and class of the objects detected by the ego-vehicle, retrieved at the output of Autoware’s detection stage[1].
- The position, heading, and class of the objects detected and validated by the ego-vehicle, retrieved at the output of Autoware’s validation stage[1].

The target object’s ground-truth position and heading, as well as the detected objects position and heading, are always expressed relative to the ego-vehicle’s right-hand coordinate system illustrated in Fig. 1.

TABLE I
CONFIGURATION OF LIDARS PARAMETERS IN CARLA

| **Parameter** | **OS2-128** | **OS2-64** | **OS1-64** |
| --- | --- | --- | --- |
| Num. channels | 128 | 64 | 64 |
| Points/s | 2,621,440 | 1,310,720 | 1,310,720 |
| Max. range | 300 m | 300 m | 300 m |
| Vertical FOV | ± 11.25º | ± 11.25º | ± 25º |
| Horizontal FOV | 360º | 360º | 360º |
| Rotation freq. | 20 Hz | 20 Hz | 20 Hz |
| Noise std. dev. | 0.08 m | 0.08 m | 0.05 m |

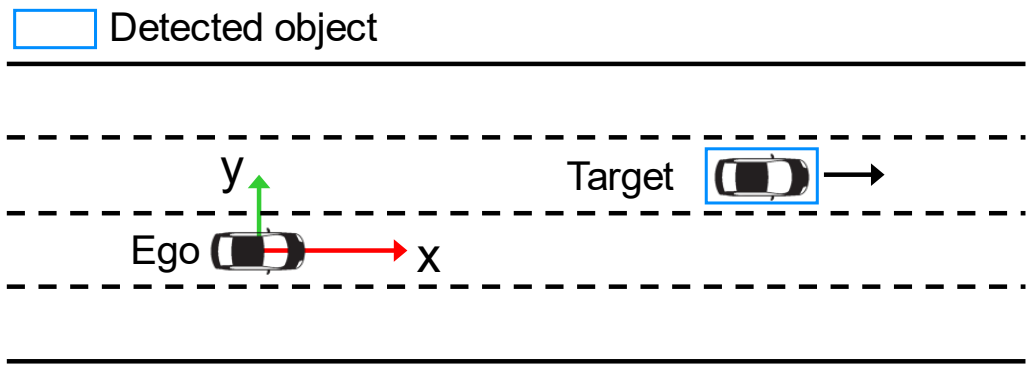

**Fig. 1**. Data collection scenario.

## III. PERCEPTION ERROR MODELS

The proposed PEMs model the object detection probability and confidence as well as the errors in estimating the detected object’s position and heading of an Autoware-based vehicle equipped with three different LiDAR models. To promote transparency, reproducibility, and further research in connected and autonomous driving, we openly release Python- and MATLAB-based implementations of all PEMs at [9].

### *A. Object Detection Probability*

The object detection probability represents the likelihood of detecting a target object. The radar plot in Fig. 2 reports the object detection probability measured at the output of the detection stage for the OS2-128 LiDAR as a function of the target object’s relative position, expressed in polar coordinates by its distance ($d$) and angle ($\theta$) with respect to the ego-vehicle. The center of the radar plot represents the ego-vehicle’s position, while the black arrow indicates its forward direction. For each distance-angle bin, the object detection probability is calculated as the ratio between the number of timesteps in which the target object is detected and the total number of timesteps in which its ground-truth position falls within that bin. A target object is considered detected if the ego-vehicle detects an object whose estimated position lies within a 5 m radius of the target's ground-truth position.

[1] The output of the detection and validation stages are collected from the `/perception/object_recognition/detection/centerpoint/objects` and `/perception/object_recognition/objects` topics, respectively.

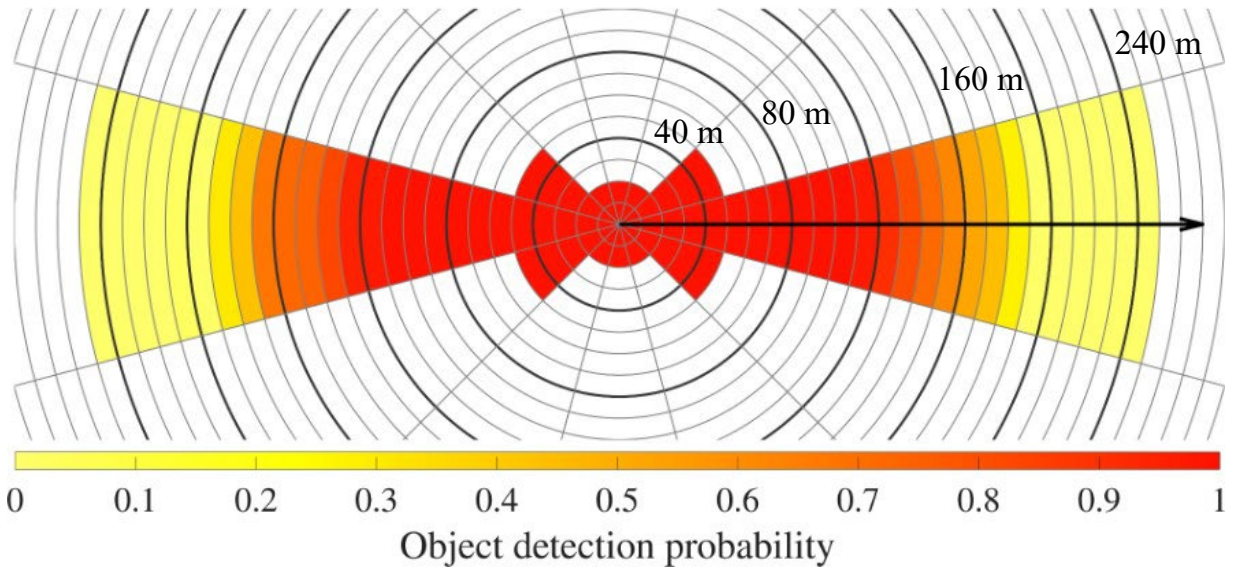

**Fig. 2**. OS2-128 LiDAR at detection stage: object detection probability as a function of the target object’s relative position. Distance bin size is 10 m, angle bin size is 30°.

Fig. 2 shows that the spatial domain over which the object detection probability can be measured and, therefore, is defined is not uniform around the ego-vehicle. For example, the object detection probability can be measured up to $d$ = 250 m in the forward direction ($\theta = 0°$), but only up to $d$ = 16 m in the lateral direction ($\theta = 90°$). This is due to the geometry of the four-lane highway used for data collection, which is only 16 m wide and, therefore, limits the range of lateral positions that can be reached by the target object. Furthermore, Fig. 2 shows that, for a given ego-target distance, the object detection probability exhibits similar values across all directions where it is defined. These observations hold for all LiDAR models considered in this work as well as for object detection probabilities measured at the validation stage. They suggest that the object detection probability can be approximated as a 1D function of the ego-target distance ($d$) defined over a 2D domain additionally constrained by the ego-target angle ($\theta$):

$$\mathcal{D} = \{(d,\theta)|0 < d < D_{lim}(\theta)\}, \tag{1}$$

where

$$D_{lim}(\theta) = \begin{cases} D_{max}, & \theta(\text{mod } 180°) \in [0°, 15°) \cup [165°, 180°) \\ 50\ m, & \theta(\text{mod } 180°) \in [15°, 45°) \cup [135°, 165°) \\ 20\ m, & \theta(\text{mod } 180°) \in [45°, 135°) \end{cases}, \tag{2}$$

with $D_{max}$ = 250 m. For all LiDAR types, we model the object detection probability at both the detection and validation stages as a Bernoulli random variable defined over the domain $\mathcal{D}$ in (1) with success probability given by the exponential function:

$$f_{exp}(d) = e^{-(ax)^b}, \tag{3}$$

where the $a$ and $b$ parameters are fitted on collected data. The fitted $a$ and $b$ parameters for the success probability of each of the six LiDAR-perception stage configurations are provided in [9] due to space limitations. Across all six configurations, the maximum RMSE is below 0.069, indicating a good fit of (3) to the collected data, and the maximum Kullback–Leibler (KL) divergence between the PEMs and the collected data distributions is lower than $3.5 \cdot 10^{-3}$, supporting the choice of a Bernoulli random variable for accurately modelling the object detection probability.

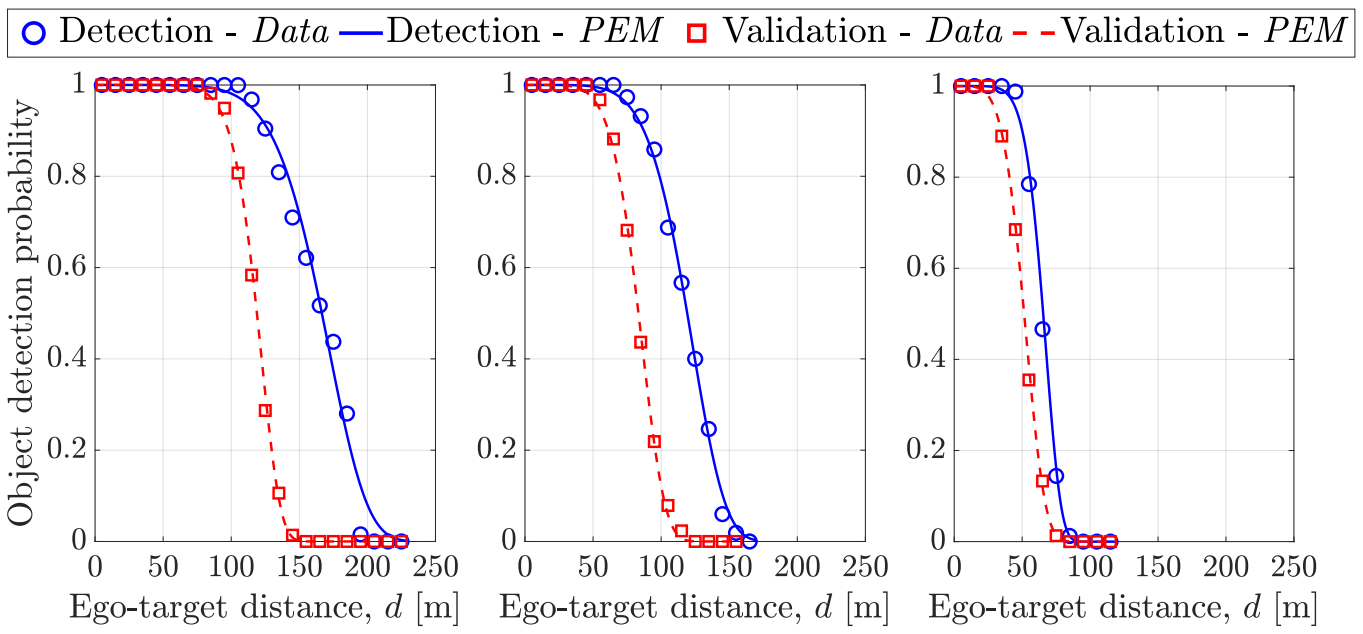

(a) OS2-128 (b) OS2-64 (c) OS1-64

**Fig. 3**. Object detection probability as function of the ego-target distance ($\theta = 0°$) for the three different LiDAR types.

Fig. 3(a)-(c) compare the object detection probabilities measured (*Data* in Fig. 3) when the target object is in front of the ego-vehicle ($\theta = 0°$) with those provided by the PEMs (*PEM* in Fig. 3) of the three LiDAR types considered in this work[2]. Each figure reports the object detection probability measured at the output of both the detection and validation stages of Autoware's perception module. Fig. 3(a) shows that the probability at the detection stage, i.e., at the output of the CenterPoint algorithm, is larger than zero up to approximately 220 m, while it drops to zero at 150 m if measured after the validation stage. This difference reflects the more conservative nature of the validation stage, which is more likely to reject detections at longer distances, where the target object's point cloud is sparser and potentially less accurate. Fig. 3(b) and Fig. 3(c) confirm this trend and illustrate the impact of different LiDAR types on the ego-vehicle's perception. The detection range, defined as the ego-target distance $d$ at which the object detection probability drops to zero, decreases from Fig. 3(a) to Fig. 3(c). This is consistent with the decreasing vertical angular resolution of the three LiDAR types[3]. A lower resolution increases the spacing between laser beams, reducing the number of points returned by the target object, particularly at longer distances. Sparser point clouds make object detect detection more challenging and reduce the object detection probability.

## *B. Object Detection Errors and Confidence*

The proposed PEMs also model other relevant perception metrics such as the detected object's longitudinal and lateral position estimation errors. We measure the longitudinal error as the absolute difference between the target object's ground truth and estimated relative position on the x-axis of the ego-vehicle's coordinate system (see Fig. 1). The lateral error is defined analogously on the y-axis. For the OS2-128 LiDAR, Fig. 4 reports the mean longitudinal and lateral position estimation errors along the forward direction ($\theta = 0°$), i.e., when the target object is in front of the ego-vehicle. In particular, Fig. 4(a) reports the mean errors measured at the output of the detection stage (*Data* in Fig. 4(a)). The results show that the longitudinal error is larger than the lateral error and that it increases sharply for $d > 150$ m, where the target object's point clouds become sparser and, therefore, object position estimates become less accurate. Sparse point clouds are filtered out by the validation stage and, as a matter of fact, position estimation errors measured at the validation stage remain confined below 0.5 m in Fig. 4(b).

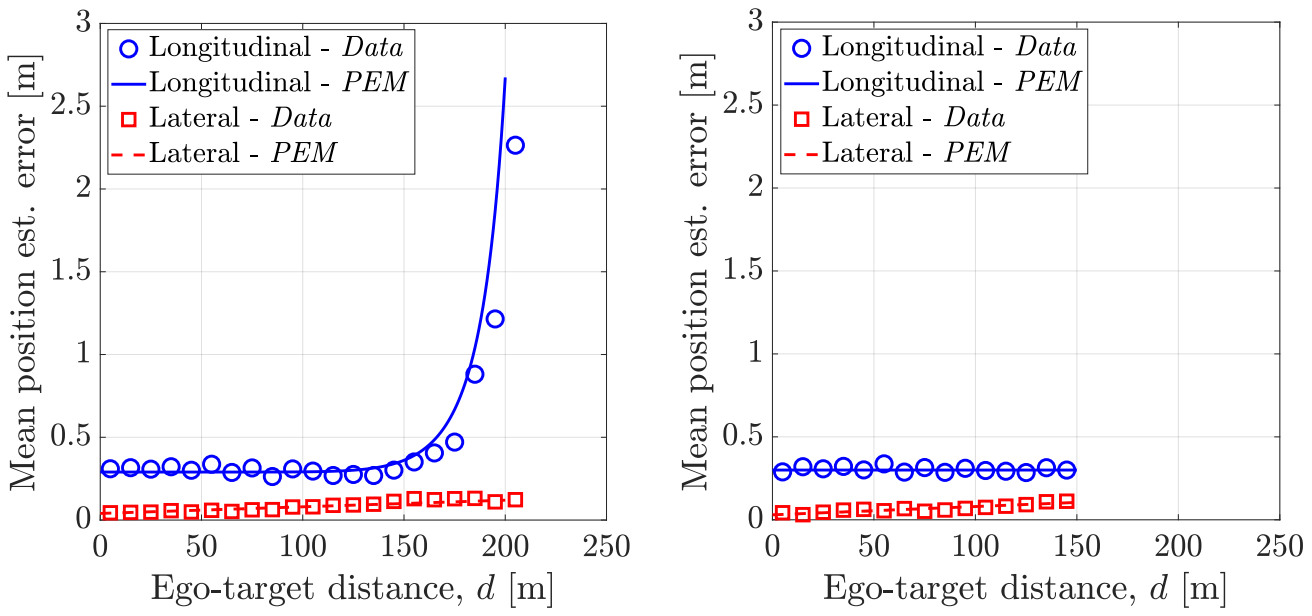

(a) Detection stage (b) Validation stage

**Fig. 4**. OS2-128 LiDAR: mean longitudinal and lateral position estimation error as function of the ego-target distance ($\theta = 0°$).

We model both longitudinal and lateral position estimation errors as Gaussian random variables with mean $\mu$ and standard deviation $\sigma$. Like the object detection probability, these errors are not uniformly defined in the space surrounding the ego-vehicle and, for a given distance $d$, they exhibit similar values across all directions where they are defined. Therefore, we approximate their $\mu$ and $\sigma$ with a 1D function of the ego-target distance ($d$) defined over the 2D domain $\mathcal{D}$ in (1). For each LiDAR type, we model the $\mu$ and $\sigma$ of longitudinal errors at the detection stage using a shifted exponential function, which provides the best fit to the collected data:

$$f_{shift_exp}(d) = a + e^{(bx)^c}. \tag{4}$$

In contrast, a linear function provides the best fit for all other cases, namely, the $\mu$ and $\sigma$ of lateral errors at detection stage, and of longitudinal and lateral errors at validation stage:

$$f_{lin}(d) = ax + b. \tag{5}$$

We fit the $a$, $b$, and $c$ parameters in (4) and (5) on the longitudinal and lateral estimation error's $\mu$ and $\sigma$ measured on the data collected for each LiDAR type at both the detection and validation stages. Due to space limitations, we report the 108 fitted parameters at [9]. Across all LiDAR types, the fitting between the longitudinal and lateral estimation error's $\mu$ and $\sigma$ modelled with (4) and (5) and measured on the collected data is excellent, as the maximum RMSE is below 0.027 m. This is also highlighted by Fig. 4, where the mean estimation error provided by the PEMs (*PEM* in Fig. 4(a) and Fig. 4(b)) closely overlaps with its counterpart measured on the collected data (*Data* in Fig. 4(a) and Fig. 4(b)). Accordingly, the KL divergence between the PEM's and collected data distribution is below $9.8 \cdot 10^{-3}$ and $3.7 \cdot 10^{-2}$ for the longitudinal and lateral estimation error, respectively, indicating that the Gaussian distribution provides an excellent fit to the observed position estimation errors. Note that, for each LiDAR-perception stage configuration, the $D_{max}$ value delimiting the longitudinal and lateral errors domain, as well as the domain of all other metrics presented in this section, is defined by the corresponding detection range, since these metrics can only be measured for detected objects.

[2] The same detection probability is observed across different $\theta$ values for the range of distances defined by the 2D domain in (1).

[3] A LiDAR's vertical angular resolution is defined by its vertical Field of View (FOV) divided by the number of laser channels.

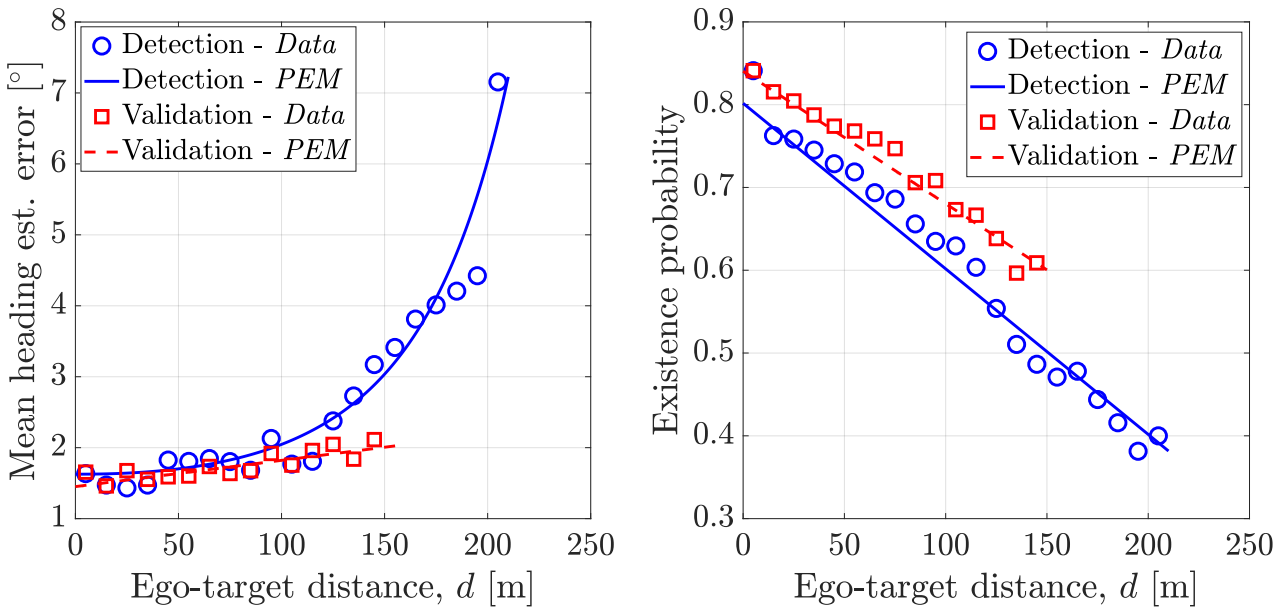

(a) Heading est. error

(b) Existence probability

**Fig. 5**. OS2-128 LiDAR: mean heading estimation error and existence prob. as function of the ego-target distance ($\theta = 0°$).

The PEMs openly released in this work also model the detected object’s heading estimation error and existence probability. We measure the heading estimation error as the absolute difference between the target object’s ground truth and estimated relative headings. The target object’s relative heading represents its direction of travel with respect to the ego-vehicle (see Fig. 1). For example, a relative heading of 0° indicates that the target object is traveling in the same direction as the ego vehicle. Fig. 5(a) reports the mean heading estimation error measured at the detection and validation stages when $\theta = 0°$. As with position estimation errors, the heading estimation error at the detection stage increases for $d > 150$ m, where the target object’s point cloud becomes sparser, while it remains limited after the validation stage. We also model the heading estimation error as a Gaussian random variable, with its $\mu$ and $\sigma$ captured by the 1D shifted exponential function in (4). The RMSE for the $\mu$ and $\sigma$ fitted on the collected data is below 0.3° for all six LiDAR-perception stage configurations, and the maximum KL divergence between the PEMs and collected data distribution is below $9.1 \cdot 10^{-3}$. All fitted $\mu$ and $\sigma$ parameters for the heading estimation error are available at [9].

The proposed PEMs also model the existence probability, which quantifies the object detection algorithm’s confidence in the actual existence of a detected object. Fig. 5(b) shows that the existence probability measured for the OS2-128 LiDAR decreases linearly with the ego-target distance. The figure also shows that the existence probability is generally higher at the validation stage than at the detection stage. This is consistent with the validation stage’s filtering of detections associated with sparser and potentially less reliable point clouds. We model the existence probability as a Gaussian random variable clipped in the [0,1] range, with its $\mu$ and $\sigma$ modelled by the 1D linear function in (5) and fitted on the collected data (with maximum RMSE < 0.02). We report the fitted parameters for the existence probability at [9]. The maximum KL divergence between the PEMs’ and the collected data distributions for the existence probability and all other metrics are summarized in Table II.

TABLE II
MAXIMUM KL DIVERGENCE OF THE PROPOSED PEMS

| Metric | Distribution | KL Divergence |
| --- | --- | --- |
| Object detection probability | Bernoulli | $3.5 \cdot 10^{-3}$ |
| Long. position estimation error | Gaussian | $9.8 \cdot 10^{-3}$ |
| Lat. position estimation error | Gaussian | $3.7 \cdot 10^{-2}$ |
| Heading estimation error | Gaussian | $9.1 \cdot 10^{-3}$ |
| Existence probability | Gaussian | $1.3 \cdot 10^{-2}$ |

## IV. CONCLUSIONS

This paper presents the first openly available set of PEMs for connected and autonomous driving research. The proposed PEMs statistically characterize key perception metrics at both the detection and validation stages of an Autoware-based vehicle equipped with three different rooftop LiDAR models, providing a computationally efficient alternative to the implementation and simulation of sensing and perception pipelines. As a result, the proposed PEMs are particularly useful for any research and engineering activity where sensing and perception are not the primary focus, but their impact on the downstream behavior of a CAD system or functionality needs to be investigated. These activities include, among others, large-scale CAD simulations as well as hardware-in-the-loop and vehicle-in-the-loop testing. Python- and MATLAB-based implementations of the proposed PEMs are available at [9].